\documentclass{article} % For LaTeX2e
\usepackage{iclr2027_conference,times}
\usepackage{natbib}

\usepackage{amsmath,amsfonts,bm}

\def\eqref#1{equation~\ref{#1}}
\def\1{\bm{1}}

\DeclareMathAlphabet{\mathsfit}{\encodingdefault}{\sfdefault}{m}{sl}
\SetMathAlphabet{\mathsfit}{bold}{\encodingdefault}{\sfdefault}{bx}{n}

\usepackage{hyperref}
\usepackage{url}
\usepackage{amsmath}
\usepackage{booktabs}
\usepackage{graphicx}
\usepackage{subcaption}
\usepackage{siunitx}
\usepackage{float}

\title{Sampling a Language Model \\by Perturbing Its Weights}

\author{Akshat Gupta$^{1*}$, Alexander Lu$^1$, Janice May Lin$^1$, Marquita Ellis$^2$, Leshem Choshen$^3$,\\ \textbf{Gopala Anumanchipalli$^1$, Chun-Liang Li$^4$}\\
$^1$UC Berkeley, $^2$IBM Research, $^3$Weizmann Institute of Science, $^4$Google
}

\iclrfinalcopy % Uncomment for camera-ready version, but NOT for submission.
\begin{document}

\maketitle
\renewcommand{\thefootnote}{\fnsymbol{footnote}}
\footnotetext[1]{Correspondence to: \texttt{akshat.gupta@berkeley.edu}}
\renewcommand{\thefootnote}{\arabic{footnote}}
\lhead{Preprint} % Overrides "Published as a conference paper at ICLR 2027"

\begin{abstract}
\textbf{Language models do not have to be sampled in token space alone. They can also be sampled in weight space.} Sampling from a language model usually means drawing tokens from its output distribution while the weights stay fixed. We instead do the reverse: we perturb the weights of a model, in effect drawing an entire model from a distribution of models centered around the original, and always pick its top-1 prediction. We call this process \textbf{weight-space sampling}, and show that the generations using weight-space sampling perform similar to standard token-space sampling. First, we define a model's \emph{top-1 distribution}, the frequency with which each token is the top-1 prediction of nearby models, and show that it closely matches the original model's token distribution at some temperature. The top-1 distribution is found by adding isotropic Gaussian perturbations to the original model weights. 
Second, we show that larger perturbation magnitudes are best matched by higher temperatures, making weight-perturbation magnitude a direct \emph{knob} for controlling the amount of stochastic variation produced by weight-space sampling.
Third, we show that this correspondence extends beyond single-token sampling. In test-time scaling experiments on code and math benchmarks, weight-space sampling reaches similar accuracy to token-space sampling, solving largely the same problems. 
Finally, we show that perturbing only the normalization layers, which hold less than 0.01\% of the parameters in the models we study, recovers most of the variation achieved by perturbing the entire model, giving a parameter-efficient path towards weight-space sampling at test time.
\textbf{With this work, we recast language model sampling from being a choice among tokens to a choice among nearby models.} 

\end{abstract}

%ending of intro
%implications --> unclear what I want to say
%usefulness of the related works, what is the takeaway from each section and AI makes you add unneccessary references can delete. 

\section{Introduction}
Sampling is a fundamental part of language-model inference \citep{holtzman2019curious}. A single model can support many plausible continuations, and sampling from its predictive distribution exposes this diversity. The usefulness of such variation has become clear through test-time scaling \citep{snell2024scaling}, where generating multiple candidate outputs can substantially improve performance. 

Conventional inference treats a language model as a single frozen function, deriving all possible output variations from decoding. However, a trained model is just one point in a high-dimensional parameter space, surrounded by nearby configurations that implement slightly different functional mappings. If nearby configurations preserve much of the model’s capabilities while changing some of its preferences \citep{gan2026neural}, then the model’s local weight-space neighborhood may also provide an additional source of inference-time variation. This motivates the central question of our work: \textbf{What kind of stochastic variation can be accessed by exploring the parameter space around a trained model?}

%However, this view of sampling is tied to the current paradigm of interacting with models, where the learned parameters are frozen during inference and variation is obtained only by sampling from the output distribution of a single learnt function. 

%We find that it can, and that the two kinds of sampling are closely related. We refer to conventional sampling, where the weights are held fixed and tokens are drawn from the model's output distribution at a nonzero temperature, as \emph{token-space sampling}. By contrast, in \emph{weight-space sampling} (WSS), we add random perturbations to the weights of the model, in effect drawing an entire model from a distribution centered around the original model, and pick its top-1 prediction at every step. No token is ever sampled, so all variation comes from the weights rather than from the decoding process. 

In this paper, we study this question by comparing conventional token-space sampling with \textbf{weight-space sampling}, where we perturb a model's parameters to draw a nearby model, and greedily decode its top-1 prediction at every step. To isolate the effect of weight-space sampling, we stick to this deterministic decoding rule. Therefore, all variation comes from the weights rather than the decoding rule, shifting the source of randomness from a choice among tokens to a choice among nearby models. %Surprisingly, we find that exploring this local parameter neighborhood closely recovers the behavior of ordinary token-space sampling.

%Perturbing the weights of a network is not new. It has been used to estimate uncertainty \citep{blundell2015weight,gal2016dropout,mehrtash2020pep}, to explore during training \citep{plappert2017parameter,fortunato2019noisynetworksexploration,salimans2017evolution,qiu2025evolution}, and recently to diversify generation \citep{yang2025many}. Our goal is different: we treat weight perturbation as a way of sampling from a language model, and ask how it relates to the token-space sampling it could stand in for.

\begin{figure}[t]
    \centering
    \includegraphics[width=\linewidth]{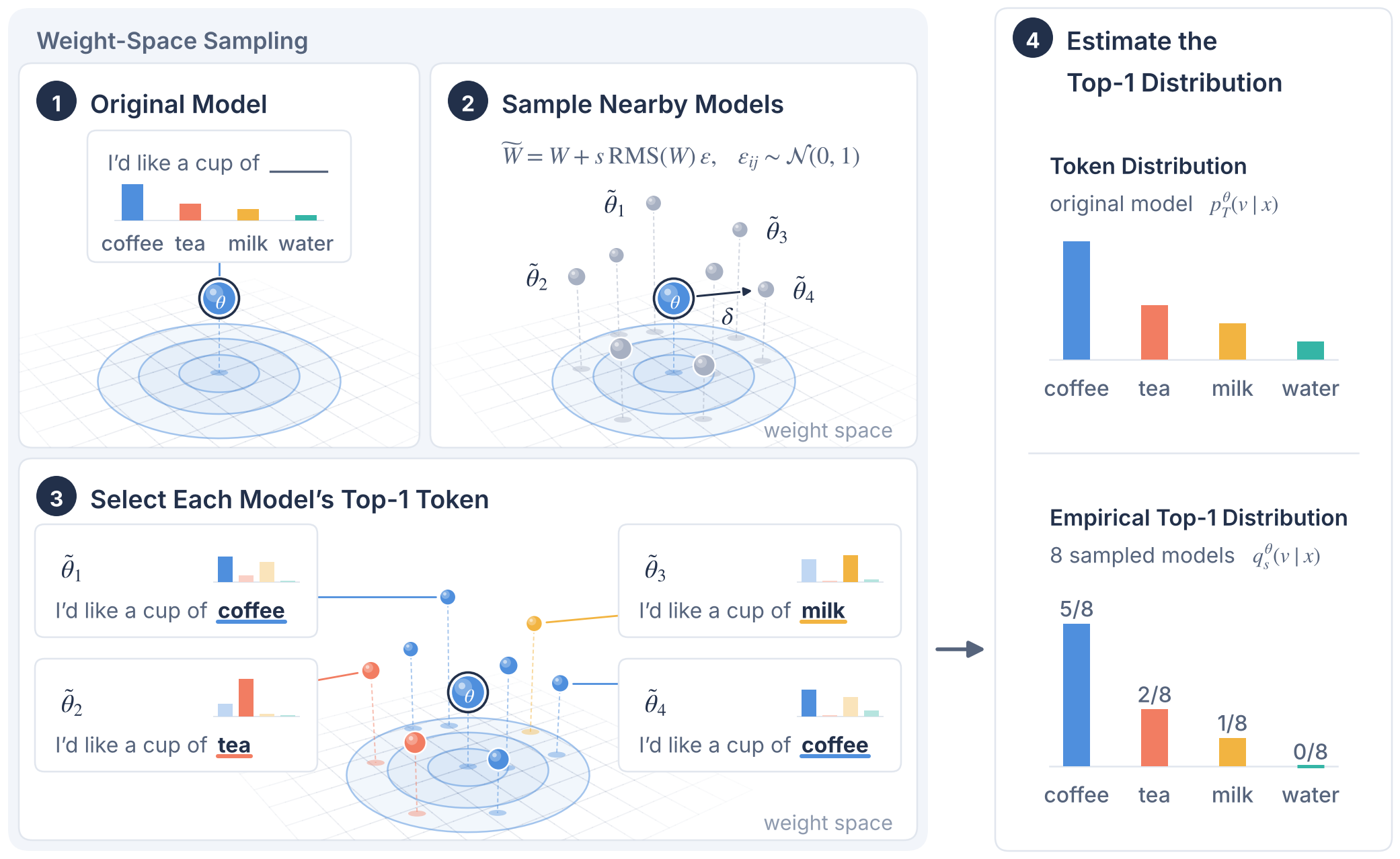}
    \caption{\textbf{Weight-space sampling and the induced top-1 distribution.}
Given a prompt $x$, we add Gaussian noise of relative strength $s$ to the original model's weights and select the perturbed model's most likely next token (steps~1--3). Each sampled model is colored by its prediction. The fraction of sampled models that rank each token $v$ first gives the empirical top-1 distribution $\hat{q}_s^\theta(v \mid x)$, which we compare with the original model's token distribution $p_T^\theta(v \mid x)$ at temperature $T$ (step~4). The example illustrates eight draws.}
    \label{fig:weight-space-sampling}
\end{figure}

To compare the two kinds of sampling, we define a model's \emph{top-1 distribution}: the frequency with which each token is the top-1 prediction across nearby models. On factual-recall prompts, we find that over an intermediate range of perturbation magnitudes, the top-1 distribution closely matches the original model's token distribution at some temperature, as measured by the Jensen--Shannon divergence between the two. Moreover, the best-matching temperature increases systematically with perturbation magnitude. Larger perturbations therefore produce top-1 distributions that resemble progressively higher-temperature sampling, \emph{making perturbation magnitude a direct knob for controlling the amount of stochastic variation produced by weight-space sampling}. This correspondence is explained to a first order by the fact that a small perturbation of the weights is approximately equal to adding random noise to logits, so picking the top-1 prediction of a perturbed model behaves approximately like sampling a token from the original model. However, this approximation breaks down with increasing values of perturbation magnitudes. Additionally, temperature scaling preserves the ordering of token preferences \citep{guo2017calibration}, whereas weight perturbations can reorder them. 

It is not obvious that the correspondence between token-space and weight-space sampling carries over to long-horizon, multi-token generation. We study this empirically with test-time scaling experiments on OLMo-3-7B-Instruct \citep{olmo2025olmo} and Qwen3-8B \citep{yang2025qwen3} across MBPP+ \citep{liu2023your}, LiveCodeBench \citep{jain2025livecodebench}, and MathArena \citep{balunovic2026matharena}, drawing multiple candidate solutions with either weight-space or token-space sampling. Surprisingly, we find that the two sampling processes reach similar accuracy, tend to solve the same problems, and produce similar families of solutions, suggesting that nearby models recover much of the same useful variation ordinarily accessed through token sampling.

%Despite this correspondence, weight-space sampling is not simply another way of rescaling the original model's token distribution. This is consistent with the first-order picture: the noise a perturbation induces is not equally large on every logit, so a token can move up or down in rank in a way that no temperature allows. The distinction becomes more pronounced at larger perturbation magnitudes, where top-1 predictions increasingly move outside the original model's highest-probability tokens and the top-1 distribution becomes less well approximated by any single temperature.

Weight-space sampling also does not require perturbing the entire model. We show that perturbing only the normalization layers, which hold less than 0.01\% of the parameters in the models we study, recovers most of the variation achieved by perturbing all of the weights. Because only a small set of parameters changes from one sample to the next, this gives a parameter-efficient path towards weight-space sampling at test time.

Consider two ways of generating sixteen solutions to a programming
problem. We can sample sixteen responses from a single language
model, or sample sixteen nearby language models and ask each for
a single greedy response. In the former, we make a fresh stochastic
decision at every token, potentially thousands of times over the
course of a generation. In the latter, every token of every response
is determined before generation even begins. Surprisingly, we find
that the two procedures recover much of the same useful variation.

Our contributions are fourfold:
\begin{itemize}
    \item We introduce the \textbf{top-1 distribution} of a language model, defined by how frequently each token ranks first under \textbf{weight-space sampling}. We show that, at moderate perturbation strengths, this distribution closely resembles the original model's next-token distribution at an appropriate temperature.

    \item We establish an empirical correspondence between
    \textbf{weight perturbation strength and sampling temperature},
    provide a first-order explanation for this correspondence,
    and characterize where it breaks down.

    \item We show that this correspondence extends to
    \textbf{multi-token generation}. Across coding and mathematical
    reasoning benchmarks, weight-space and token-space sampling
    achieve comparable accuracy, solve largely the same problems,
    and produce structurally similar correct programs.

    \item We show that perturbing only the \textbf{normalization
    layers}, containing less than $0.01\%$ of the model parameters,
    recovers much of the variation induced by perturbing the
    entire model.
\end{itemize}

Together, our findings suggest that much of the variation expressed
by a language model through its output distribution is also reflected
in the local geometry of its parameter space.

\section{Weight-Space Sampling}\label{sec:wss}

A language model assigns probabilities to many possible continuations of a prompt. In ordinary \emph{token-space sampling} for model parameters $\theta$ and a prefix $x$, the next token $v$ is drawn from a probability distribution $p_T^\theta$ over all possible tokens. The functional form of the distribution is written as:
\[
    p_T^\theta(v \mid x)
    =
    \frac{\exp(z_\theta(x)_v / T)}
         {\sum_{u \in \mathcal{V}} \exp(z_\theta(x)_u / T)},
\]
where $z_\theta(x)_v$ is the logit value for token $v$ and $T>0$ is the decoding temperature. Higher temperatures spread probability more evenly across the vocabulary $\mathcal{V}$. %We use $T=0$ to denote greedy decoding, which selects the highest-scoring token at each step. 

%We can draw a token at each step from a fixed model, or draw a nearby model once before generating the first token and then take its top prediction at every step. Finally, we introduce a top-1 distribution to describe whether the tokens that the original model is most likely to sample are also favored by nearby models.

In contrast, we define \emph{weight-space sampling (WSS)} to shift the randomness before the decoding step. Instead of sampling a token from the output distribution, WSS always selects the most-probable token of the output distribution. To add stochastic variation, WSS instead samples multiple models around a given model. We first draw a nearby model by adding isotropic Gaussian noise $\varepsilon$ to each parameter tensor $W$ of the original model. Since different tensors can have different magnitudes, we scale the noise by the root-mean-square (RMS) value of $W$ so that the perturbation is relative to the scale of each tensor:
\[
    \widetilde W = W + s\,\mathrm{RMS}(W)\,\varepsilon,
    \qquad
    \mathrm{RMS}(W) = \frac{\lVert W\rVert_F}{\sqrt{|W|}},\qquad\varepsilon_{ij} \sim \mathcal{N}(0, 1),
\]
where $|W|$ is the number of entries in $W$ and $s \geq 0$ sets the \emph{perturbation strength}. The above process is performed for each weight matrix in the model. We represent the parameters of the resulting model by $\tilde{\theta}$. 

Weight-space sampling for generating each token can create an effective token distribution created due to differences in preferences of neighborhood model. We call this the \emph{top-1 distribution} of a model, which can be written as:

\[
    q_s^\theta(v \mid x)
    =
    \Pr_{\tilde{\theta}}\!\left[
        v = \arg\max_{u \in \mathcal{V}} z_{\tilde{\theta}}(x)_u
    \right].
\]

where $q_s^\theta$ is the top-1 distribution of tokens for models in the neighborhood of $\theta$ for a relative perturbation strength $s$. We estimate $q_s^\theta(v \mid x)$ as the fraction of sampled models that rank $v$ first for the prefix $x$. At $s=0$, all sampled models recover the original model's greedy prediction, just as token-space sampling does at $T=0$. 

%In particular, we are interested in the following questions: \textbf{As $c$ increases, how does the diversity of greedy next-token predictions change? At each $c$, how closely can weight-space sampling reproduce the distribution of those token-space sampling?}

%1. Token-space sampling and weight-space sampling, stated precisely: the noise distribution, and perturbation magnitude as a multiple of the weights' root-mean-square size.

\begin{figure*}[t]
\centering
\begin{subfigure}[t]{.325\linewidth}\centering
\includegraphics[width=\linewidth]{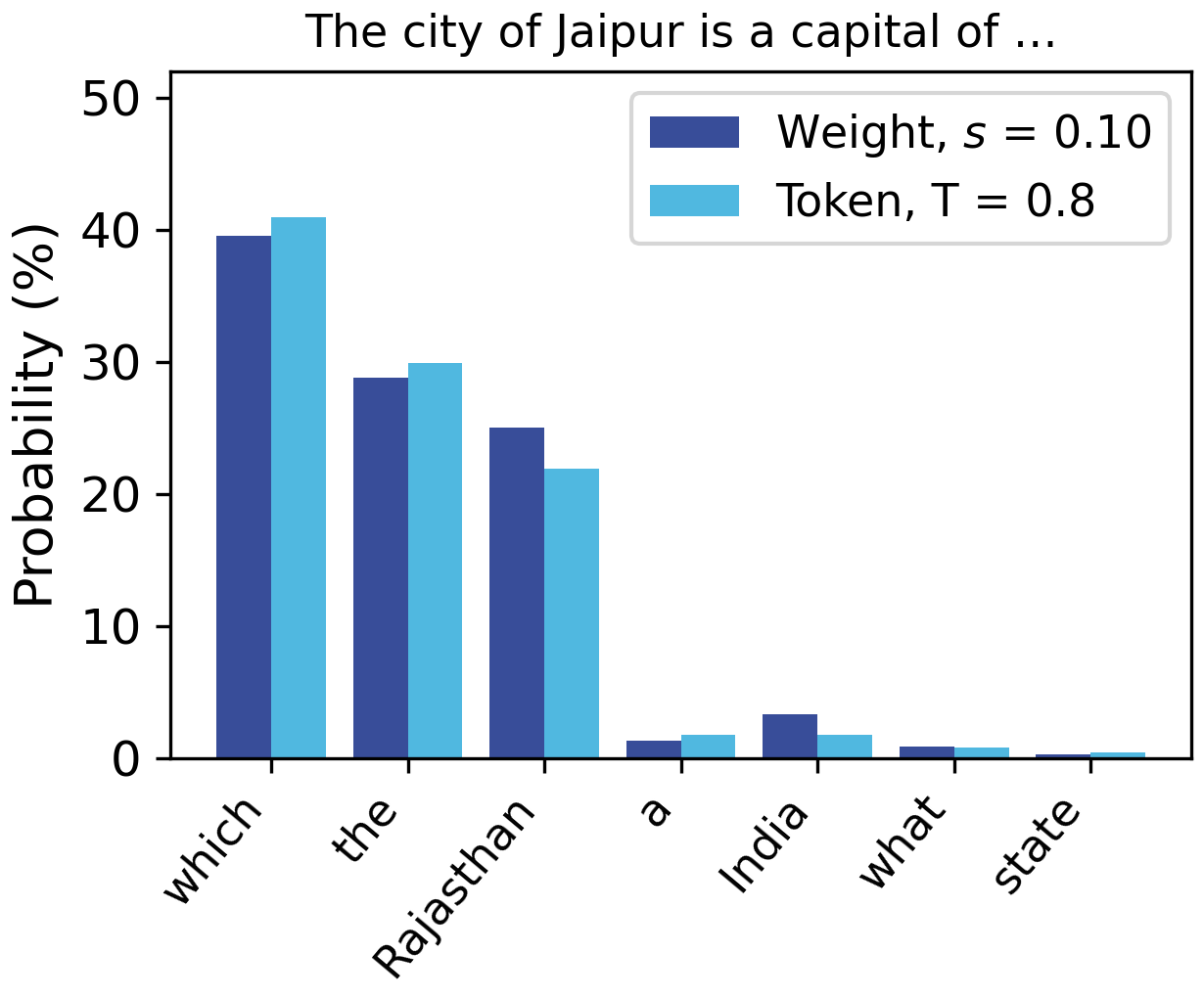}
\caption{Similar probabilities}
\label{fig:wt-fita}
\end{subfigure}%
\hfill%
\begin{subfigure}[t]{.325\linewidth}\centering
\includegraphics[width=\linewidth]{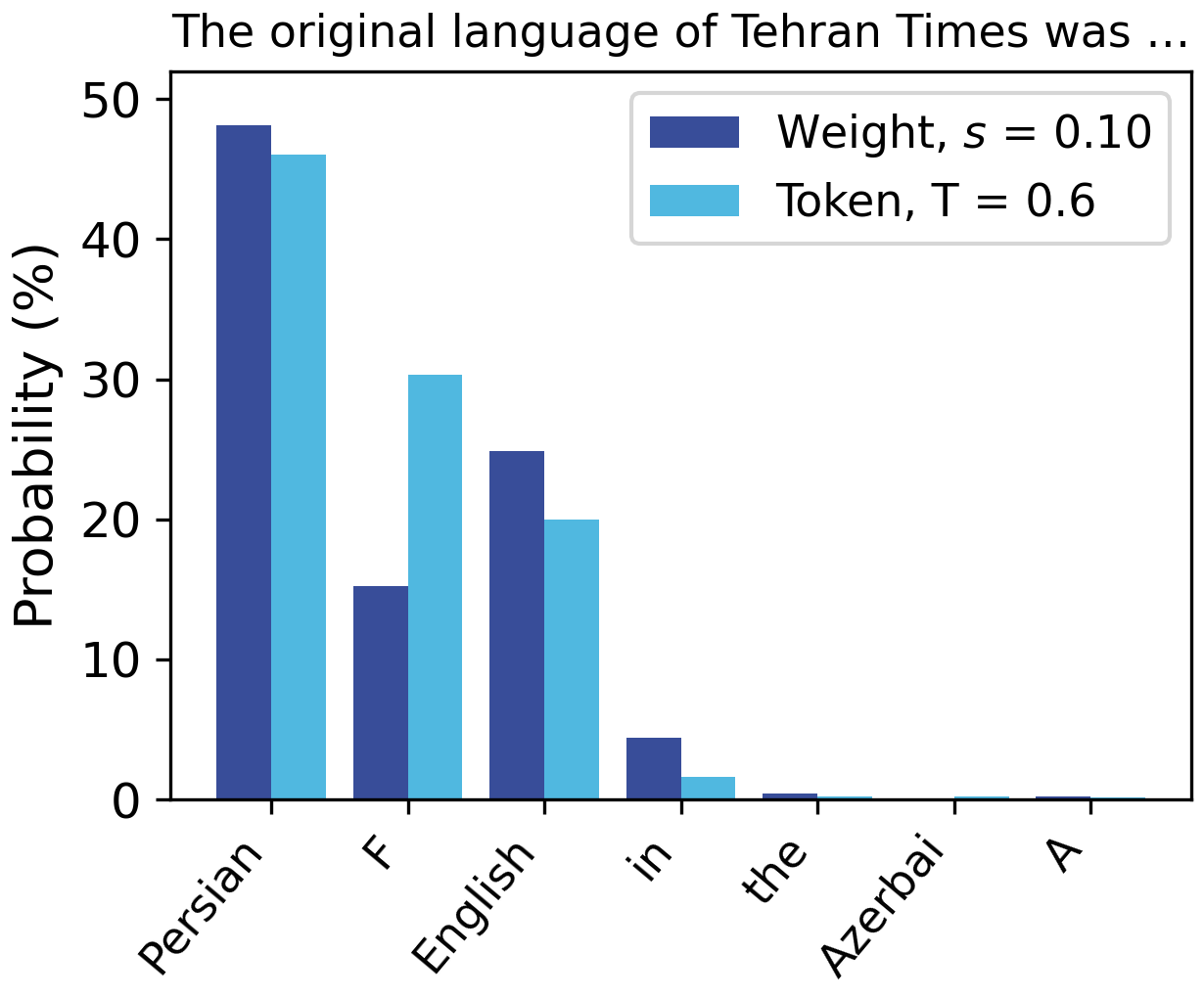}
\caption{Rearranged token order}
\label{fig:wt-fitb}
\end{subfigure}%
\hfill%
\begin{subfigure}[t]{.325\linewidth}\centering
\includegraphics[width=\linewidth]{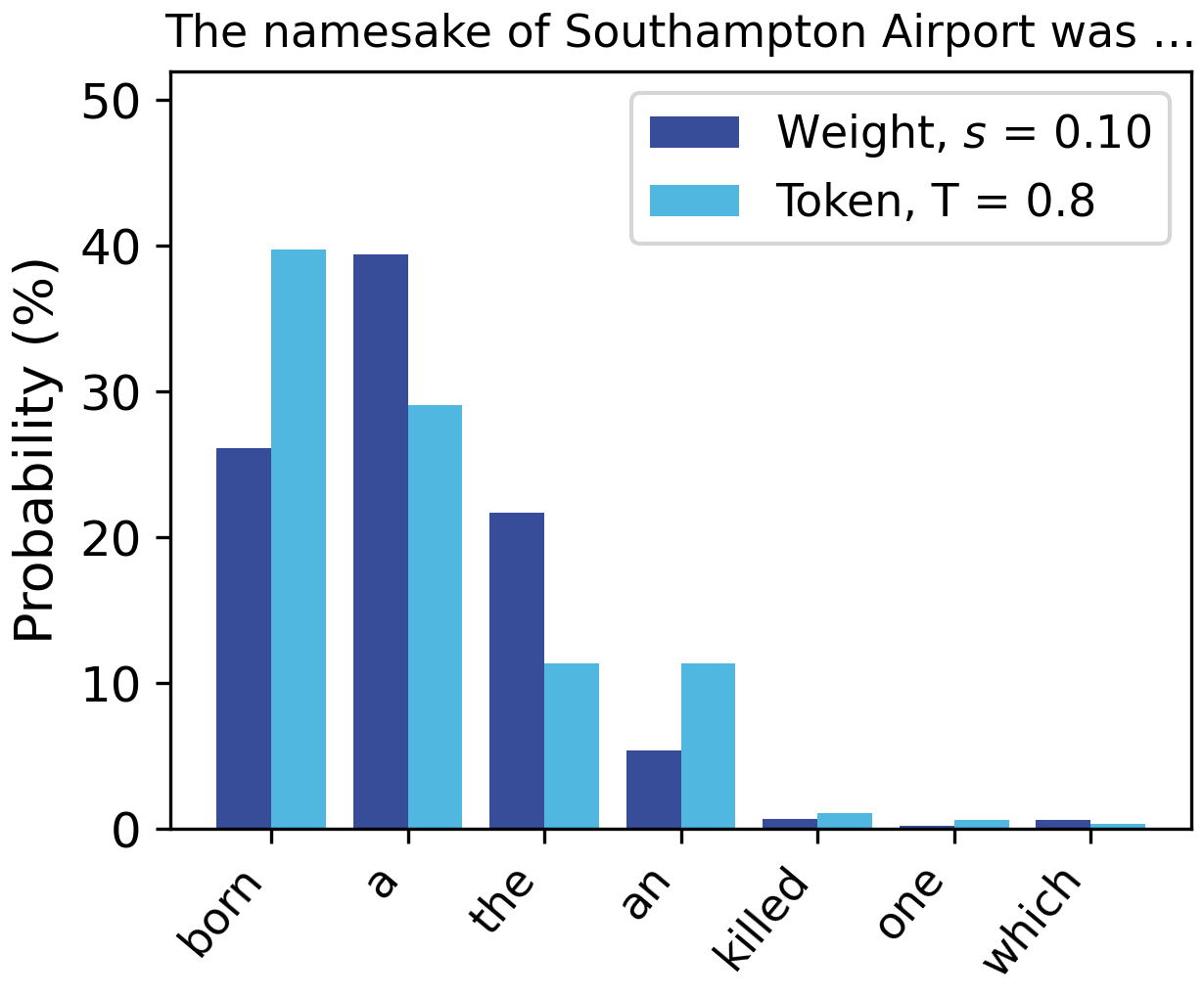}
\caption{Different leading token}
\label{fig:wt-fitc}
\end{subfigure}
\caption{Next-token probabilities for three selected factual-recall prompts with Qwen3-8B-Base. Each panel displays the seven leading tokens under the fitted temperature in descending probability order. Bars retain their original probabilities. Weight-space probabilities are frequencies across 1,000 full-weight perturbations at $s=0.10$.}
\label{fig:wt-fit}
\end{figure*}

\section{Comparing Token-Space and Weight-Space Sampling}\label{sec:token-space-and-wss}
We start by studying the relationship between the top-1 distribution of neighborhood models around the model parameters ($q_s^\theta(v \mid x)$) with the output token distribution generated by the same model ($p_T^\theta(v \mid x)$).

\paragraph{Dataset and Models:} We construct a dataset of 1,000 sentence completions from the LAMA TRex \citep{petroni2019language} and PopQA \citep{mallen2023not} datasets. The datasets ask factual recall questions  used to study the resulting token distribution during token- and weight-space sampling. We use Qwen3-8B \citep{yang2025qwen3} and Olmo-3-7B-Instruct \citep{olmo2025olmo} for this experiment.
%However, we do not evaluate the model on its ability to generate the correct answer, but merely study the resulting token distribution during token- and weight-space sampling. We use Qwen3-8B and Olmo-3-7B-Instruct for this experiment.

%examine the first generated token given the same prompt. At each perturbation strength, we measure how often each token is the greedy prediction across perturbed models and compare those frequencies with the probabilities assigned by the original model at each tested temperature.

%\subsection{From factual-recall prompts to next-token distributions}
%We constructed 1,000 sentence-completion prompts for Qwen3-8B and Olmo-3-7B-Instruct. For 975 prompts, we drew subject--relation--object facts from LAMA TRex, selecting 39 facts for each of 25 relations. We inserted the subject into a relation-specific template and used the object as the reference continuation. An example prompt might look like: \emph{The headquarters of Waterloo Maple were in...}, whose reference ontinuation is \emph{Waterloo}. We added 25 more individually screened facts from PopQA. 

%We required that appending a space and the reference answer add exactly one token while leaving the tokenization of the prefix unchanged. This makes it possible for the model to supply the entire reference answer at the position we measure. A model can also choose a token such as \emph{the} that begins a longer continuation. Our analysis count every such choice because our question concerns the distribution of predictions, irrespective of factual accuracy.

\paragraph{Experimental Setup:} For each prompt $x$ and perturbation strength $s$, we record the greedy next tokens from 1,000 perturbed models drawn around our chosen models at parameters represented by $\theta$. This gives us 1,000 top-1 predictions for each prompt and perturbation-strength pair $(x,s)$, which we use to approximate $q_s^\theta$. For the same prefix, we use the original model's logits to compute the probability $p_T^\theta(v\mid x)$. We use Jensen--Shannon divergence (JSD) $JS_{div}$ to compare the output distribution with the top-1 distribution. We compute JSD over the full vocabulary, including tokens that receive probability under temperature sampling but never win under perturbation.

% We select the temperature that minimizes Jensen--Shannon divergence (JSD) for that prompt:
% \[
%  T^*(x,c)\in\underset{T\in\mathcal T}{\arg\min}\;
%  \mathrm{JSD}\bigl(q_c(\cdot\mid x),p_T(\cdot\mid x)\bigr).
% \]
% We compute JSD over the full vocabulary, including tokens that receive probability under temperature sampling but never win under perturbation. A JSD of zero means that the two distributions assign the same probability to every token. 
% Table~\ref{tab:qwen-next-token-distributions} reports the median of the 1,000 prompt-specific temperature fits at each strength.

\subsection{Perturbation Strength as a Knob for Stochastic Variations in WSS} \label{sec:knob}
Some comparisons between the output distributions ($p_T^\theta(v \mid x)$) and their top-1 distributions ($q_s^\theta(v \mid x)$) for selected prompts can be seen in Figure \ref{fig:wt-fit}. Figure \ref{fig:wt-fita} shows an example where the best matching top-1 distribution for temperature $T=0.8$ happens at perturbation strength value $s=0.1$, and the relative ranking of tokens are preserved. This shows the first-order linearization effect of weight perturbations at moderate values of perturbation strength. Figure \ref{fig:wt-fit} also shows that for similar values of perturbation magnitude ($s=0.1$), we can observe a change in the relative ordering of tokens for different prompts. This is shown in Figure \ref{fig:wt-fitb}, where the leading token remains the same while the remaining tokens get reordered, whereas Figure \ref{fig:wt-fitc} shows that this reordering can also affect the most-probable token. Therefore, \emph{unlike token-space sampling, weight-space sampling is not order-preserving.} %Across all 1,000 prompts, this top-1 shift is substantial as shown in Figure~\ref{fig:aggregate-analysisc}. By $s=0.10$, perturbed models choose a different top-1 token than the unperturbed model on $71\%$ of Qwen prompts and $49\%$ of OLMo prompts.

As these examples are only qualitative observations from a few prompts, we next evaluate the relationship between perturbation strength and the resulting top-1 distributions more systematically across the full dataset.

%Some comparisons between the output distributions ($p_T^\theta(v \mid x)$) and their top-1 distributions ($q_s^\theta(v \mid x)$) for selected prompts are shown in Figure~\ref{fig:qwen-next-token-distributions}. Figure~\ref{fig:qwen-next-token-distributions}a shows the closest match to temperature $T=0.8$ occurring at perturbation strength $s=0.1$, reflecting the local first-order behavior of weight perturbations. Figures~\ref{fig:qwen-next-token-distributions}b and~\ref{fig:qwen-next-token-distributions}c show that at the same perturbation strength ($s=0.1$), token rankings can shift across prompts---preserving the top token while reordering lower-ranked ones in Figure~\ref{fig:qwen-next-token-distributions}b, and changing the top token itself in Figure~\ref{fig:qwen-next-token-distributions}c. Because these examples are only qualitative observations from a few prompts, we next evaluate the relationship between perturbation strength and temperature more systematically across the full dataset.

\begin{figure*}[t]
\centering
\begin{subfigure}[t]{.325\linewidth}\centering
\includegraphics[width=\linewidth]{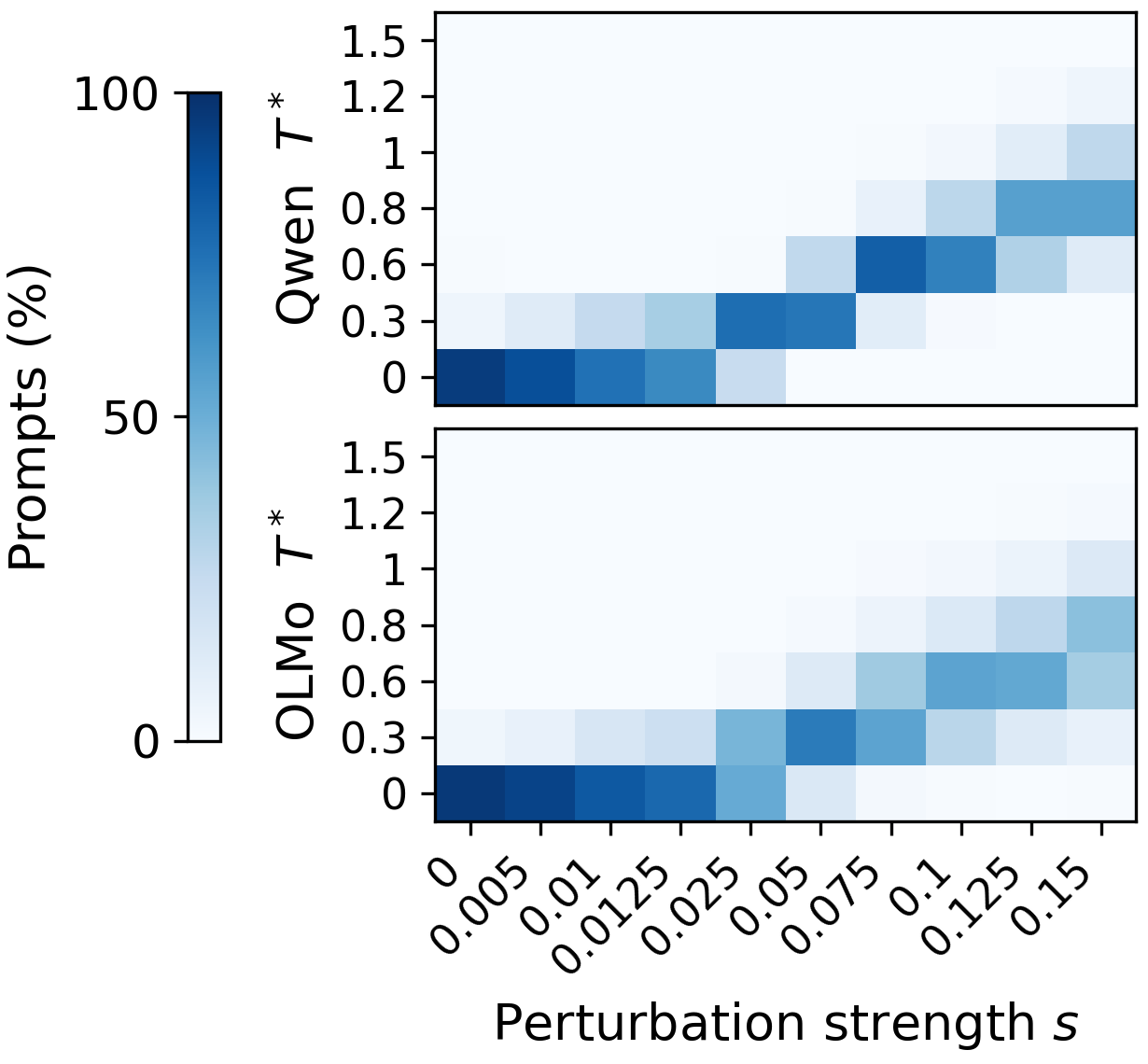}
\caption{Temperature fits}
\label{fig:aggregate-analysisa}
\end{subfigure}%
\hfill%
\begin{subfigure}[t]{.325\linewidth}\centering
\includegraphics[width=\linewidth]{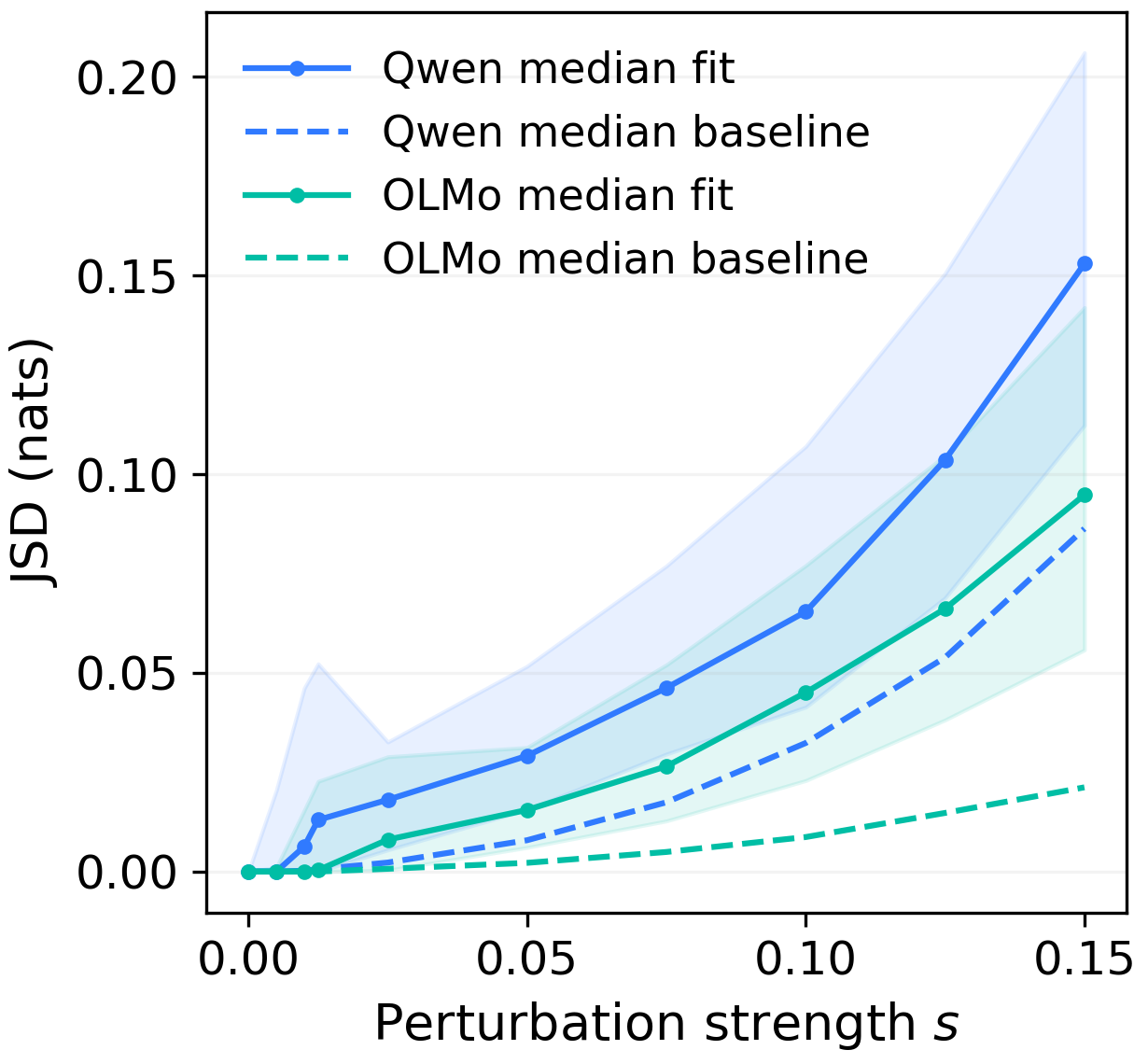}
\caption{Residual mismatch}
\label{fig:aggregate-analysisb}
\end{subfigure}%
\hfill%
\begin{subfigure}[t]{.325\linewidth}\centering
\includegraphics[width=\linewidth]{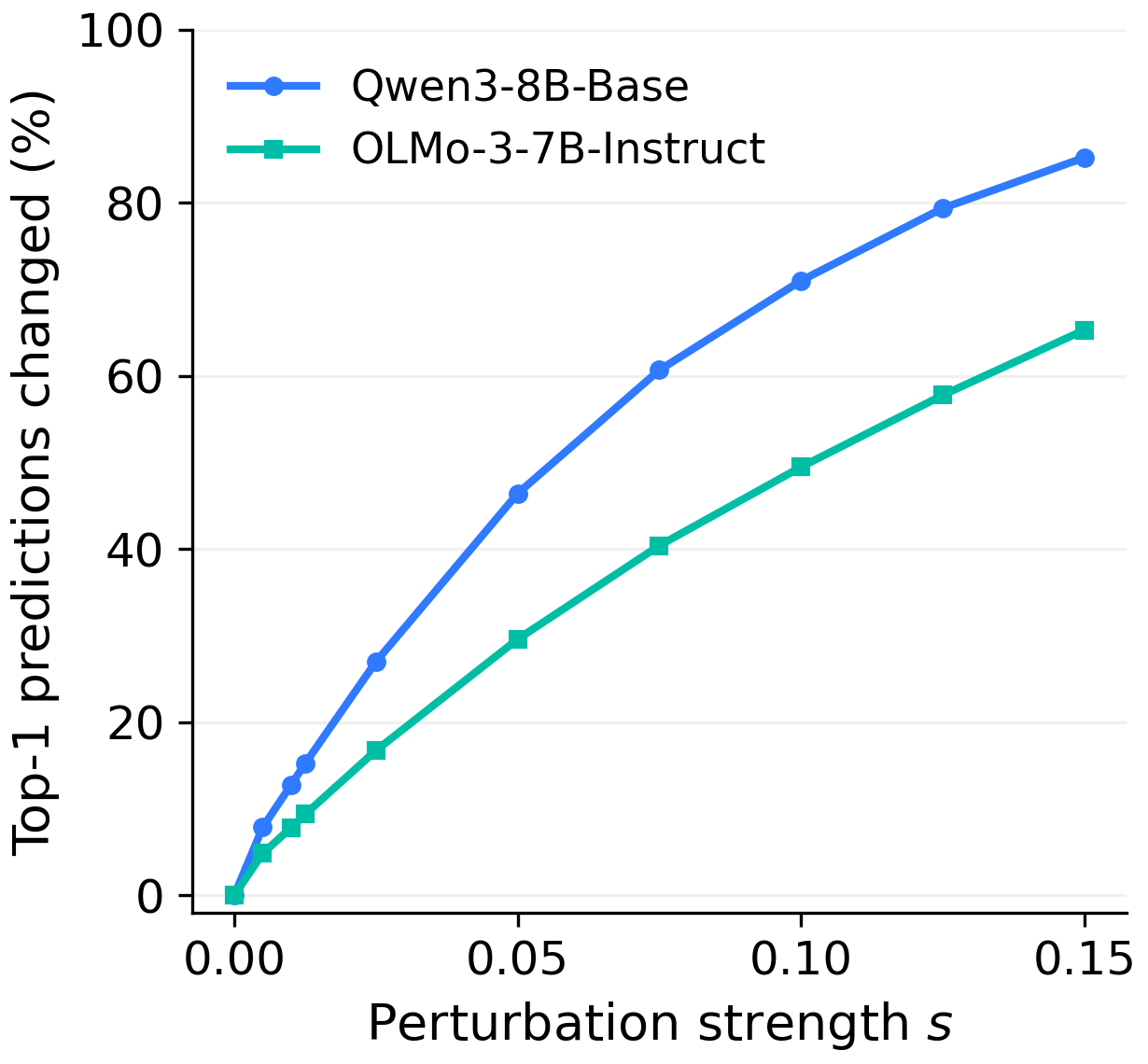}
\caption{Changes in top-1 prediction}
\label{fig:aggregate-analysisc}
\end{subfigure}
\caption{Effect of full-weight perturbation strength $s$ on next-token predictions across 1,000 factual-recall prompts. (a) Each column gives the percentage of prompts for which each tested temperature minimizes full-vocabulary JSD, for Qwen (top) and OLMo (bottom). Appendix~\ref{app:temp-fits} gives the exact percentages. (b) Solid lines show the median of these per-prompt minimum divergences, with shading spanning the 25th to 75th percentiles. Dashed lines show the median JSD between the empirical token distributions from the first and last 500 perturbation draws. (c) Fraction of draws (in percent) whose greedy prediction differs from the paired $s=0$ prediction for the same prompt.}
\label{fig:aggregate-analysis}
\end{figure*}

\paragraph{Stronger perturbations favor higher temperatures.}
For each perturbation strength $s$, we start by finding the temperature ($T^*$) that minimizes the full-vocabulary JSD between output distribution ($p_T^\theta(v \mid x)$) and the top-1 distributions ($q_s^\theta(v \mid x)$) for each prompt. This gives us a corresponding $T^*$ value for each of the 1,000 prompts for every value of perturbation strength $s$. For a particular value of perturbation strength, the percentage of prompts corresponding to a specific $T^*$ value is shown in Figure~\ref{fig:aggregate-analysisa}.

At the smallest nonzero perturbation strength ($s=0.005$), $T^*=0$ gives the closest match for 87.9\% of Qwen prompts and 92.3\% of OLMo prompts. Therefore, all models in the neighborhood of perturbation strength $s=0.005$ prefer the same top-1 greedy prediction as the original model. At $s=0.025$, 75.8\% of Qwen prompts favor $T^*=0.3$, while OLMo prompts are split between $T^*=0$ (51.3\%) and $T^*=0.3$ (46.8\%). This shows that at an increased value of perturbation strength, the top-1 token preference of the sampled models begins to differ from the original model's greedy prediction. The overall trend of Figure~\ref{fig:aggregate-analysisa} shows that as we increase the perturbation strength, the equivalent matching output distributions correspond to higher temperature values. Detailed percentages for each $(T^*,s)$ pair can be found in Appendix~\ref{app:temp-fits}. %This presents an equivalence between perturbation strength and temperature as a source of stochastic variations in the resulting output distributions. 

%

%At $s=0.075$, 82\% of Qwen prompts select $T^*=0.6$, while the most common fit for OLMo is $0.3$ (54\%).

% \begin{figure*}[t]
% \centering
% \includegraphics[width=\linewidth]{figures/section3/prompt_examples.png}
% \caption{Next-token probabilities for three selected factual-recall prompts with Qwen3-8B-Base. Each panel displays the ten leading tokens under the fitted temperature in descending probability order. Bars retain their original probabilities. Weight-space probabilities are frequencies across 1,000 full-weight perturbations at $c=0.10$.}
% \label{fig:qwen-next-token-distributions}
% \end{figure*}

% \begin{figure*}[t]
% \centering
% \includegraphics[width=\linewidth]{figures/section3/aggregate_comparison.png}
% \caption{Effect of full-weight perturbation strength $c$ on next-token predictions across 1,000 factual-recall prompts. (a) Each column gives the percentage of prompts for which each tested temperature minimizes full-vocabulary JSD, for Qwen (top) and OLMo (bottom). (b) Solid lines show the median of these per-prompt minimum divergences, with shading spanning the 25th to 75th percentiles. Dashed lines show the median JSD between the empirical token distributions from the first and last 500 perturbation draws. (c) Fraction of draws (in percent) whose greedy prediction differs from the paired $c=0$ prediction for the same prompt.}
% \label{fig:aggregate-comparison}
% \end{figure*}

\paragraph{The closest temperature leaves a larger discrepancy at higher strengths.}
At $s=0.15$ in Figure~\ref{fig:aggregate-analysisa}, both models most often select $T^*=0.8$, but the closest temperature starts to become more dispersed: only 56\% of Qwen prompts and 42\% of OLMo prompts select that temperature. We next evaluate the distribution of the JSD values at different values of perturbation strengths in Figure~\ref{fig:aggregate-analysisb}. Here, for each perturbation strength value, we plot the median of each prompt's minimum JSD (at its best-fitting $T^*$) across all 1,000 prompts. 

The median JSD value increases as the perturbation strength increases. Figure~\ref{fig:aggregate-analysisa} shows that the best-matching temperature value increases for increasing perturbation strength, whereas Figure~\ref{fig:aggregate-analysisb} shows that the median JSD value with the best matched temperature value also increases with increasing perturbation values, with a larger spread. This means that as perturbation strength increases, the match with the closest $T^*$ value gets worse with increasing perturbation strength. To verify that this growing gap is not merely finite-sample estimation noise, the dashed baseline curves show the median JSD between the first and last 500 perturbation draws for each prompt, which remain well below the fitted-temperature discrepancy. Together, Figures~\ref{fig:aggregate-analysisa} and~\ref{fig:aggregate-analysisb} show that while perturbation strength acts as an effective temperature knob at low-to-moderate strengths, larger perturbations increasingly depart from any single temperature-scaled token distribution.

%A First-Order Explanation of the Temperature Correspondence
\subsection{Why Weight Perturbations Mirror Temperature (and When They Don't)}
\label{sec:mechanism}

We have seen that the top-1 distribution is well matched by the token distribution at some value of temperature, and this effective temperature rises with perturbation strength. This is not obvious. Token-space sampling adds randomness at the moment a token is picked, whereas weight-space sampling adds randomness to the weights, before the model has computed anything. Why should the two behave alike? 

We show that both sampling processes can be approximately represented as noise being added to the logits of the original model and picking the top-1 token. This is exact for token-space sampling, and holds approximately for weight-space sampling when the perturbation is small.

\paragraph{Token-space sampling adds Gumbel noise to logits:}
Drawing a token from $p_T^\theta(\cdot \mid x)$, the token distribution at temperature $T$, gives exactly the same result as adding independent Gumbel noise to each logit and picking the top-1 token. This is known as the Gumbel-max trick \citep{gumbel1954statistical, maddison2014sampling}:
\begin{equation}
    v = \arg\max_{u \in \mathcal{V}} \left[ z_\theta(x)_u + T\,G_u \right], \qquad G_u \sim \mathrm{Gumbel}(0, 1)
    \label{eq:gumbel_max}
\end{equation}

The temperature $T$ multiplies the noise, so a higher temperature adds more noise and lets lower-ranked tokens win more often. This equality is exact in the case of token-space sampling and Gumbel noise addition to logits.

\paragraph{Weight-space sampling does the same, approximately:}
In weight-space sampling, the noise is added to the weights instead. Let $\delta = \tilde{\theta} - \theta$ be the perturbation added to the weights of the original model. From Section~\ref{sec:wss}, we know that $\delta = s\,\eta$, where $\eta = \mathrm{RMS}(W)\epsilon$ is the Gaussian noise before it is scaled by $s$. When the perturbation is small, we can approximate the logits of the nearby model with a first-order Taylor expansion:
\begin{equation}
    z_{\tilde{\theta}}(x) \approx z_\theta(x) + J_\theta(x)\,\delta
    \label{eq:taylor}
\end{equation}
where $J$ is the Jacobian of the logits with respect to the weights. Substituting $\delta = s\,\eta$:
\begin{equation}
    z_{\tilde{\theta}}(x) \approx z_\theta(x) + s\,G^{w}, \qquad \ \text{where } G^{w} = J_\theta(x)\,\eta
    \label{eq:logit_noise}
\end{equation}
Here $G^{w}$ is the noise vector added to the logits. Each entry of $G^{w}$ is a weighted sum of the entries of Gaussian noise vector $\eta$, with the weights given by one row of the Jacobian ($J_\theta(x)$). Since a weighted sum of zero-mean Gaussian numbers is also a zero-mean Gaussian, $G^{w}$ is a zero-mean Gaussian noise vector. Note that while $\eta$ is isotropic within each weight matrix, this isotropy no longer holds for $G^w$.

%In the region where the linearization assumption holds, weight-space sampling therefore has the same form as token-space sampling with the Gumbel-max trick, where noise is added to the logits of the original model and the top-1 token is picked. The difference lies in the distribution the noise is sampled from, where weight-space sampling samples noise from a Gaussian distribution instead of the Gumbel noise added previously.

\paragraph{Perturbation strength plays the role of temperature at small values of $s$:}
Placing the two kinds of sampling side by side:
\begin{equation}
\begin{aligned}
    \text{token-space sampling:} \quad & v = \arg\max_{u \in \mathcal{V}} \left[ z_\theta(x)_u + T\,G_u \right] \\
    \text{weight-space sampling:} \quad & v \approx \arg\max_{u \in \mathcal{V}} \left[ z_\theta(x)_u + s\,G^{w}_u \right]
\end{aligned}
\label{eq:side_by_side}
\end{equation}
The two differ in only two places: the number that multiplies the noise ($T$ or $s$), and the noise itself ($G$ or $G^{w}$). The temperature $T$ and the perturbation strength $s$ sit in the same place. Both multiply the noise, so both decide how large the noise is compared with the gaps between the logits. When the noise is small, the top-ranked token almost always wins. As the noise grows, lower-ranked tokens overtake it more often. Raising $s$ therefore spreads the top-1 distribution over more tokens, in the same way that raising $T$ spreads the token distribution. This explains the mechanistic equivalence between perturbation strength and temperature, and why larger perturbations are best matched by higher temperatures (Section~\ref{sec:knob}). %Since the noise grows in proportion to $s$, the matching temperature should also grow in proportion to $s$. Figure~\ref{fig:olmo-wt-fit}a shows this shift for both models: the median best-fitting temperature rises from $0.3$ at $s=0.05$ to $0.6$ at $s=0.10$ and $0.8$ at $s=0.15$.

It also suggests why the same perturbation strength is matched by different temperatures on different prompts. The noise $G^{w}$ depends on the Jacobian, which changes with the model and the prefix, so the same $s$ can induce different logit-noise magnitudes and patterns from one prompt to the next.

\paragraph{Where the two differ:}
Even under this first-order view, the two methods differ in two key ways. First, Gumbel noise $G$ is i.i.d.\ across tokens, whereas $G^w = J_\theta(x)\eta$ is an anisotropic Gaussian whose variance differs across tokens and whose entries are correlated. Because a lower-ranked token can receive larger noise than a higher-ranked one, weight-space sampling can reorder token rankings relative to the unperturbed output distribution (Section~\ref{sec:knob}). Second, the linearization itself only holds for small perturbations. As $s$ grows, higher-order terms become non-negligible, causing the top-1 distribution to depart from any single temperature-scaled distribution (Figure~\ref{fig:aggregate-analysisb}).

\begin{center}
\begin{minipage}{\linewidth}\centering\small
\setlength{\tabcolsep}{3pt}
\resizebox{\linewidth}{!}{\begin{tabular}{@{}llrrrrrrrrr@{}}
\toprule
&&&\multicolumn{3}{c}{Token-space sampling}&\multicolumn{3}{c}{Weight-space sampling}&\multicolumn{2}{c}{Difference}\\
\cmidrule(lr){4-6}\cmidrule(lr){7-9}\cmidrule(l){10-11}
Model & Benchmark & Greedy & $T^\star$ & pass@1 & pass@16 & $s^\star$ & pass@1 & pass@16 & $\Delta_1$ & $\Delta_{16}$\\
\midrule
OLMo-3-7B & MBPP+ & 61.38 & 1.20 & 56.07 & 80.54 & 0.100 & 56.21 & 80.19 & $+0.14$ & $-0.35$ \\
 & LiveCodeBench & 18.71 & 0.80 & 18.66 & 40.94 & 0.025 & 19.74 & 40.16 & $+1.08$ & $-0.78$ \\
 & MathArena & 38.54 & 0.60 & 36.84 & 61.69 & 0.025 & 36.75 & 60.07 & $-0.09$ & $-1.62$ \\
\midrule
Qwen3-8B & MBPP+ & 68.78 & 1.20 & 66.29 & 80.10 & 0.075 & 61.84 & 83.64 & $-4.45$ & $+3.54$ \\
 & LiveCodeBench & 26.02 & 0.30 & 25.58 & 40.74 & 0.025 & 24.74 & 42.30 & $-0.84$ & $+1.56$ \\
 & MathArena & 17.36 & 1.00 & 17.79 & 43.40 & 0.0125$^{*}$ & 17.33 & 37.38 & $-0.46$ & $-6.02$ \\
\bottomrule
\end{tabular}}
\captionof{table}{Single-candidate accuracy and problem coverage within 16 attempts. Greedy decoding uses $T=s=0$. For each method, we report pass@1 and pass@16 at the setting ($T^\star$ or $s^\star$) with the highest observed pass@16. Scores are percentages. $\Delta_k$ is weight-space minus token-space pass@$k$, in percentage points. $^{*}$At this setting, 28.6\% of generations reached the token limit.}\label{tab:bestofw_main}
\end{minipage}
\end{center}

\section{Weight-Space Sampling Beyond Single Token Generation}\label{sec:multitoken}
% In the previous section we compared weight-space sampling to token space sampling 

%The previous section compared the two sampling procedures at a fixed prefix on next-token prediction. However, each generated token in a complete trajectory changes the prefix for subsequent predictions. Our next goal is to examine accuracy and behavioral differences between the two methods over longer trajectory coding and math tasks.

The previous section compared the two sampling procedures at a fixed prefix on next-token prediction. In a full generation, however, each generated token changes the prefix for subsequent steps, and the two methods handle this trajectory differently: token-space sampling draws fresh independent noise at every decoding step, whereas weight-space sampling reuses the same perturbed weights across the entire sequence. Because these trajectory-level dynamics differ fundamentally, it is not obvious whether the single-token correspondence carries over to multi-step generation. We therefore examine the two methods on long-trajectory coding and math tasks.

\paragraph{Experimental Setup:} We evaluate OLMo-3-7B-Instruct and Qwen3-8B on MBPP+ \citep{liu2023your} and LiveCodeBench \citep{jain2025livecodebench} for code generation and MathArena \citep{balunovic2026matharena} for mathematical reasoning. We use pass@$k$, the proportion of problems with at least one correct solution out of $k$ generated candidates. We focus on pass@16 to compare both methods at a common budget of 16 solutions per problem. We also report pass@1, which measures the accuracy of an individual solution at each point.

% Over here maybe introduce the benchmarks we use.
\subsection{Comparable Multi-Token Performance Across Coding and Math}

%The results can be seen in Table \ref{tab:bestofw_main}. On OLMo, we see that token-space and weight-space sampling differ by at most 1.62\% in pass@16 across the three benchmarks, while this is much larger for Qwen at 6.02\% (Table ~\ref{tab:bestofw_main}). On Qwen/MBPP+, weight sampling yields lower accuracy for an individual solution (61.84\% versus 66.29\%), yet solves a larger fraction of problems within 16 attempts (83.64\% versus 80.10\%). Qwen/LiveCodeBench follows the same pattern. 

The results can be seen in Table \ref{tab:bestofw_main}. Despite their different trajectory-level dynamics, weight-space and token-space sampling achieve broadly comparable multi-token performance. Both substantially improve pass@16 over greedy decoding, and neither uniformly dominates the other. On OLMo-3-7B, the two methods stay within 1.62 percentage points in pass@16 across all three benchmarks. On Qwen3-8B, weight-space sampling outperforms token-space sampling on both coding benchmarks (+3.54 pp on MBPP+ and +1.56 pp on LiveCodeBench), trading slightly lower single-sample accuracy (pass@1) for stronger coverage across 16 attempts. 

Notably, across five of the six settings, weight-space sampling, which greedily decodes under a fixed weight perturbation, avoids degeneration \citep{holtzman2019curious} and matches or exceeds token-space sampling. The only large gap appears on Qwen3-8B/MathArena (-6.02\%), where 28.6\% of weight-space generations hit the token limit. This is the one setting where greedy decoding's classic vulnerability to repetition and over-generation \citep{holtzman2019curious} resurfaces. We come back to this in Section~\ref{sec:combine}.

Overall, the single-token correspondence largely carries over to multi-step reasoning: fixed weight perturbations match per-step token sampling across most coding and math settings without requiring per-step stochasticity. Additional analysis can be found in Appendix~\ref{app:behavior_overlap}.

% \begin{figure}[t]
%     \centering
%     \includegraphics[width=0.47\linewidth]{old_figures/grida_olmo_mbpp_pass16.pdf}\hfill
%     \includegraphics[width=0.47\linewidth]{old_figures/grida_olmo_matharena_pass16.pdf}
%     \caption{Pass@16 (\%) on OLMo. The top row varies temperature alone and the left column varies perturbation strength alone. On MBPP+ (left), combining the two reaches 81.9\%. On MathArena (right), the best cell lies in the temperature-only row.}
%     \label{fig:joint_examples}
% \end{figure}

%\subsection{High Problem and Structural Overlap Between Both Methods}
%Beyond aggregate pass@16 scores, we also test whether the two methods solve different subsets of problems or produce structurally different solutions. We find that across benchmarks, they largely solve the same problems, with only minor differences favoring weight-space sampling on Qwen/MBPP+ and token-space sampling on OLMo/MathArena. On coding tasks, correct programs from both methods also share similar syntax, control-flow constructs, and imported libraries, with cross-method overlap closely matching the overlap between two independent samples from the same method. Full methodology, metrics, and per-benchmark breakdowns are provided in Appendix~\ref{app:behavior_overlap}.

\subsection{Combining Weight-Space Sampling with Token-Space Sampling}\label{sec:combine}
We finally test whether sampling tokens from a perturbed model improves pass@16 beyond either method alone. For each candidate solution, we draw a fresh weight perturbation and evaluate all combinations of $s \in \{0, 0.05, 0.075, 0.1\}$ and $T \in \{0, 0.3, 0.6, 1.0\}$ (full grids in Appendix~\ref{app:joint_grid}).

On OLMo/MBPP+, either method alone already raises pass@16 from 61.38\% under greedy decoding to roughly 80\%, while combining them adds only 1.52 percentage points. Across all four coding comparisons, joint sampling improves pass@16 by 1.23--2.34 percentage points over the stronger single method. On MathArena, temperature sampling alone still leads the best joint setting by 1.39 percentage points on OLMo and 2.09 percentage points on Qwen. Crucially, adding moderate temperature largely resolves the greedy-decoding failure mode of pure weight-space sampling. On MathArena, pass@16 jumps from 36.11\% to 40.97\% on Qwen and from 58.33\% to 61.11\% on OLMo, closing most of the gap to temperature sampling alone. 

%Overall, joint sampling yields modest gains on coding and mitigates greedy-decoding degradation on math, whereas stacking high $s$ and high $T$ degrades performance as both knobs over-noise the same logit space.

\section{Parameter-Efficient Weight-Space Sampling}

So far, we have shown that weight-space sampling provides a viable alternative to token-space sampling, achieving comparable next-token distributions and multi-step reasoning performance by injecting stochasticity directly into the parameters. However, perturbing billions of weights per sample is impractical during deployment. We therefore explore parameter-efficient implementations of weight-space sampling. 

In our early explorations, we experimented with perturbing different subsets of layers, including performing low-rank perturbations and perturbing only certain types of layers (e.g. attention-only or MLP-only perturbations). We found that the most parameter-efficient way to induce stochastic variation that is equivalent to full-parameter perturbation is to perturb the normalization layers of the model (LayerNorm \citep{ba2016layer} or RMSNorm \citep{zhang2019root}). Intuitively, because normalization layers sit directly on the residual stream and govern the geometry and scale of intermediate hidden representations before each block \citep{gupta2026geometric}, perturbing their parameters propagates structured variation across the entire network while modifying a very small proportion of weights.

We therefore introduce \textit{Norm-Layer Weight-Space Sampling} and test whether it recovers both the distributional and task-level behavior of full-weight perturbations. 

%finding that it closely matches full-weight sampling across realistic perturbation strengths while exhibiting saturation at extreme values of $s$.

%Full weight-space sampling closely matches temperature sampling, but it requires billions of weight perturbations. We introduce \textit{normalization layer sampling}, which perturbs only the normalization layers throughout the model and thus modifies only 0.01\% of parameters. We analyze whether normalization layer sampling recovers the distributional and task-level behavior of full sampling, and find that it reproduces similar next-token shifts and downstream reasoning gains as full-weight sampling while displaying potential saturation boundaries at extreme values of $s$.

% EDITING NOTE: might want to mention ablations/other layers tested somewhere.
% EDITING NOTE: add more details for experiments

\begin{figure}[t]
    \centering
    \begin{subfigure}[b]{0.32\linewidth}
        \centering
        \includegraphics[width=\linewidth]{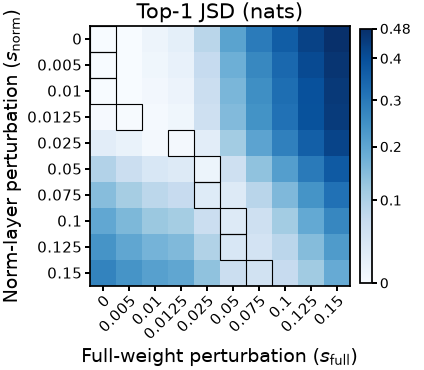}
        \caption{}
        \label{fig:norm_sampling_a}
    \end{subfigure}\hfill
    \begin{subfigure}[b]{0.32\linewidth}
        \centering
        \includegraphics[width=\linewidth]{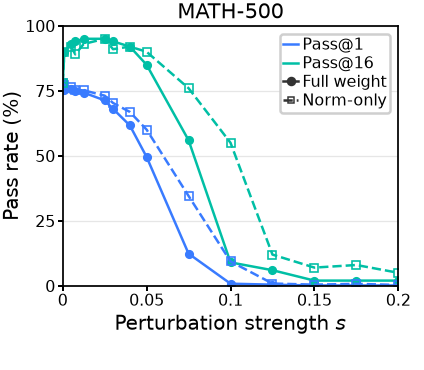}
        \caption{}
        \label{fig:norm_sampling_b}
    \end{subfigure}\hfill
    \begin{subfigure}[b]{0.32\linewidth}
        \centering
        \includegraphics[width=\linewidth]{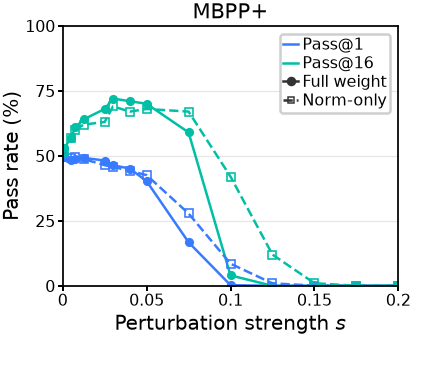}
        \caption{}
        \label{fig:norm_sampling_c}
    \end{subfigure}
    \caption{Normalization layer sampling closely matches full weight-space sampling. \textbf{(a)} Pairwise median JSD between full-weight and norm-only next-token predictions across 1,000 factual recall prompts on Qwen3-8B-Base (lowest-JSD $s_{\text{full}}$ for each $s_{\text{norm}}$ outlined). \textbf{(b, c)} Pass@1 and pass@16 across 12 perturbation strengths $s \in [0, 0.2]$ on 100-question subsets of MATH-500 and MBPP+ (Qwen3-1.7B).}
    \label{fig:norm_sampling}
\end{figure}
\subsection{Norm-Layer WSS Matches Full-Weight Perturbation Top-1 Distribution}

% Overview of repeated next-token experiments and similarity to temperature. JSD comparisons on the factual recall prompts to show the very high similarities between the two approaches. Also of note: the relationship is roughly linear but not 1-to-1 in alpha values. [Key figure: JSD matrix between full & layernorm only]

We compare the top-1 distributions of Norm-Layer WSS with full-parameter WSS on Qwen3-8B over the same 1,000 factual recall prompts from Section~\ref{sec:token-space-and-wss}. We compute pairwise JSD across tested values of $s_{\text{full}}$ and $s_{\text{norm}}$, which represent the respective perturbation strengths when perturbing all parameters versus just the normalization layers. We report the median JSD value across all prompts in Figure~\ref{fig:norm_sampling_a}.

% % may need to explain experiment details and/or repeat with Olmo. 
% \begin{figure}[H]
%     \centering
%     \captionsetup{justification=raggedright, singlelinecheck=false}
%     \includegraphics[width=0.75\linewidth]{full_vs_norm_jsd.png}
%     \caption{Pairwise median JSD between full-weight and normalization layer (norm-only) next-token predictions across 1,000 factual recall prompts with Qwen3-8B-Base. The cells with the lowest-JSD $c_{\text{full}}$ for each $c_{\text{norm}}$ are outlined.}
%     \label{fig:placeholder}
% \end{figure}

Norm-Layer WSS closely recovers the next-token distributions of full-parameter WSS across all perturbation strengths. Note that this match does not need to lie along the main diagonal. For every $s_{\text{norm}}$, there is a corresponding $s_{\text{full}}$ with a very small median JSD (0.000 to 0.047 nats). Because Norm-Layer WSS perturbs only a tiny fraction of weights ($\ll0.01\%$), each weight requires a larger perturbation scale to induce the same shift in the output distribution as full-parameter perturbation. As a result, the best matches shift below the diagonal, as shown in Figure~\ref{fig:norm_sampling_a}. For example, $s_{\text{norm}} = 0.05$ matches $s_{\text{full}} = 0.025$, $s_{\text{norm}} = 0.10$ matches $s_{\text{full}} = 0.05$, and $s_{\text{norm}} = 0.15$ matches $s_{\text{full}} = 0.075$. In practice, this simply amounts to recalibrating the hyperparameter $s$. Once rescaled, Norm-Layer WSS induces nearly the same next-token variation as perturbing the entire model.

\subsection{Norm-Layer WSS Matches Full-Weight Perturbation in Downstream Tasks}

Matching next-token distributions in JSD is encouraging, but small single-step discrepancies can still compound over long reasoning chains. We next evaluate Norm-Layer WSS on actual downstream tasks following Section~\ref{sec:multitoken}. To perform a dense sweep across perturbation scales, we evaluate both Norm-Layer WSS and full-parameter WSS on Qwen3-1.7B (with thinking disabled) over fixed, randomly sampled 100-question subsets of MATH-500 \citep{lightman2023lets} and MBPP+. We evaluate 12 perturbation strengths spanning $s \in [0, 0.2]$ with $k = 16$ samples per problem and report both pass@1 and pass@16 in Figures~\ref{fig:norm_sampling_b} and~\ref{fig:norm_sampling_c}.

Across both benchmarks, Norm-Layer WSS closely tracks the pass@1 and pass@16 trajectories of full-parameter WSS, reaching nearly identical peak pass@16 performance. Just as we observed in the next-token JSD comparison, the Norm-Layer WSS curves simply shift toward slightly higher values of $s$: because perturbing only normalization layers injects less variance at a given scale, both peak performance and high-noise degradation occur later than under full-parameter perturbation (for example, pass@16 drops below 60\% at $s_{\text{full}} = 0.075$ versus $s_{\text{norm}} = 0.10$ on both MATH-500 and MBPP+).

Taken together, our results show that perturbing less than 0.01\% of parameters in the normalization layers is sufficient to recover both the distributional and downstream reasoning behavior of full-parameter WSS, making weight-space sampling practical for lightweight, adapter-style inference.

% EDITING NOTE: more analysis may be needed

%\subsection{Sampling deviations at saturation boundaries}
% WIP section; need to run code analysis.

% A few notes on different variations found in behavior between layernorm and full perturbation, such as truncation rate plateauing before a certain point. This isn’t fully fleshed out yet, and can also run some further analysis on this. It might also be interesting, if appropriate, to mention/hypothesize about the nature of LN-only changes compared to full weight changes for the future (shifts/scales vs other changes).

% - partial hypothesis/conjecture: layernorm is stretch/shift mainly, rather than smaller changes. the result is the same, but weight space/output changes are less granular. hence it inherently has some structural differences from best of w, but appears to perform similarly - needs more analysis (i recall there being a ZO paper about this? was it the neural thickets extension?)

% - sidenote takeaway: what does it mean that a single layer/type of layer can represent so much of the variance etc? 

% - sidenote: might be useful to keep an appendix of other layers tried

% Sidenote: If there are additional tests/ablation tests that were done showcasing performance when isolating other layers that might be interesting to include in the appendix.

\section{Implications for Training and Serving Language Models}\label{sec:discussion}
In this work, we recast language model sampling from being a choice among tokens to a choice among nearby models. Our results show that much of the variation accessed through token-space sampling can also be accessed through weight-space sampling, with comparable accuracy and similar families of solutions (Section~\ref{sec:multitoken}), and that the perturbation strength plays the role of the temperature (Section~\ref{sec:token-space-and-wss}). The behavior is largely the same, but the randomness now sits in the model weights rather than in the decoding process, and this changes what it can be used for. We discuss two implications of this correspondence for how language models are trained and served.

\subsection{Data-Level Correspondence Between GRPO and Evolution Strategies}

Recent work has shown that Evolution Strategies (ES) can fine-tune language models using greedy decoding \citep{qiu2025evolution}. ES and GRPO \citep{shao2024deepseekmath} differ in where they introduce randomness. GRPO generates multiple rollouts from a fixed model through token-space sampling. ES generates rollouts greedily from multiple perturbed models. Despite exploring in different spaces, weight-space and token-space sampling achieve comparable single-sample accuracy and problem coverage, and recover similar families of solutions (Section~\ref{sec:multitoken}).

Our experiments with weight-space sampling explains why ES can explore effectively without stochastic decoding. Perturbing the weights already induces much of the variation that GRPO gets by sampling tokens. Our results also give the noise scale in ES a clear meaning as the weight-space counterpart of the sampling temperature in GRPO (Section~\ref{sec:token-space-and-wss}). This opens up the possibility of comparing the two methods at matched levels of exploration. 

%Matched noise scale and temperature would therefore decouple the data confound in the two methods, isolating differences in how ES and GRPO learn to credit assignment in the respective algorithms.

%Both methods are known to follow the gradient of the average reward of their own rollouts \citep{salimans2017evolution}. What separates them is credit assignment. GRPO assigns credit in token space, whereas ES assigns credit in weight space.

\subsection{Serving a Population of Models Is Like Sampling from One}

Population serving \citep{gupta2026population} proposes to deploy a population of perturbed copies of a model instead of a single model. The provider accumulates rewards for each perturbed model and periodically updates the original model using Evolution Strategies \citep{qiu2025evolution}. This enables a model to continually learn from the compute already spent on inference. However, this raises an important question: does serving perturbed models come at the cost of inference quality? 

On the tasks we study, our results show that it does not. A response from a randomly perturbed model is correct about as often as a response sampled from the original model. At each method's best pass@16 configuration, single-sample accuracy differs by at most 1.1 percentage points in five of our six model--benchmark pairs (Table~\ref{tab:bestofw_main}). A population of perturbed models also solves largely the same problems and generates similar families of solutions as repeated sampling from a single model (Section~\ref{sec:multitoken}). At small perturbation strengths, single-sample accuracy stays close to that of the unperturbed model on the two benchmarks in Figure~\ref{fig:norm_sampling}.

The variation induced by weight perturbations is therefore similar to the variation users already experience under temperature sampling. The correspondence between perturbation strength and temperature (Section~\ref{sec:token-space-and-wss}) also gives a natural knob for controlling how much variation users see. Our results suggest that the exploration required for continual learning through population serving can be achieved while maintaining inference quality comparable to conventional token-space sampling.

\section{Related Work}
\label{sec:related}

\textbf{Sampling in language models.} Language models are almost always sampled in token space. Temperature, top-$k$ \citep{fan2018hierarchical}, and nucleus sampling \citep{holtzman2019curious} reshape the output distribution and then draw a token from it, trading off the quality and diversity of the text. Sampling many responses has become central to language model reasoning, where self-consistency and repeated sampling improve accuracy and problem coverage \citep{wang2023self,brown2024large,snell2024scaling}, and where the temperature decides how much the responses vary \citep{du2025optimizing}. In all of this work, the weights are fixed and the randomness sits in the decoding step. We instead study what happens when randomness is added to the weights of the model instead. 

\textbf{Sampling from distributions over models.} Sampling the weights of a network is an old idea. Bayesian neural networks treat the weights as random variables and average the predictions of sampled networks to capture uncertainty \citep{blundell2015weight,gal2016dropout,daxberger2021laplace}. PEP \citep{mehrtash2020pep} uses a perturbation scheme similar to ours: it adds Gaussian noise of a single scale to the weights of a trained network and averages the predictions. For language models, \citet{zhang2026tokur} use low-rank weight perturbations to estimate token-level uncertainty in reasoning. These methods average over the sampled models or use their disagreement. We instead decode each sampled model greedily and study how its predictions are distributed.  

For a single token, this top-1 distribution follows perturb-and-MAP \citep{papandreou2011perturb,hazan2012partition}, which draws samples by perturbing the scores of an optimization problem and solving it deterministically, with the Gumbel-max trick as the exact special case \citep{huijben2022review}. What we add is the comparison: at moderate perturbation strengths, the top-1 distribution of a language model closely matches its own token distribution at some temperature.
%% the contrast and takeaway in these two paragraphs is not clear. not even clear why some of these references are here. 

\textbf{Decoding from sampled models.} Closer to our use are works that decode from the sampled models. \citet{wu2020generating} train a translation model with dropout-based variational inference and decode from sampled models to produce diverse translations. B-Trans \citep{yang2025many} adds a Gaussian offset after each normalization layer of a pretrained language model and keeps the offset fixed for a whole sequence. Against sampling at $T=1$, it reports higher embedding diversity on INFINITY-CHAT and better pass@$k$ scaling on MMLU-Pro. It also compares a fixed offset with one redrawn at every token, and finds the fixed offset more accurate. Rather than proposing weight noise as a better source of diversity, we study its correspondence with temperature sampling across perturbation strengths and temperatures, and find that the two recover much of the same variation.

\textbf{Exploration in parameter space.} Weight perturbation is also a classic way to explore. In reinforcement learning, parameter-space noise replaces action-space noise \citep{sehnke2010parameter,plappert2017parameter,fortunato2019noisynetworksexploration} and is the basis of Evolution Strategies \citep{salimans2017evolution}. \citet{plappert2017parameter} note that the scale of parameter noise is hard to interpret, and calibrate it by its effect in action space, an early counterpart of the correspondence we measure between perturbation strength and temperature. Recent work has brought parameter-space exploration to language model post-training, through Evolution Strategies \citep{qiu2025evolution} and by generating the rollouts for reinforcement learning with verifiable rewards from perturbed weights \citep{bai2026learning,venkatkrishna2026parameter,yang2025many}. These works report that weight noise helps exploration during training. We ask a question that comes before training: at a fixed model, how does the variation from weight noise compare with the variation from temperature? We find that the two give access to largely the same variation (Sections~\ref{sec:token-space-and-wss} and~\ref{sec:multitoken}), which is the basis for the correspondence between Evolution Strategies and GRPO in Section~\ref{sec:discussion}.

\textbf{Weight-space neighborhoods of pretrained models.} \citet{gan2026neural} propose that diverse task experts are dense around pretrained weights and can be found by random perturbation and selection. In concurrent work, \citet{dufour2026rethinking} question whether these gains require task experts. They show that a persistent random bias added directly to the logits of a frozen model recovers much of the improvement, and that temperature sampling with voting is competitive on strong models. The difference is in what we measure. They ask whether the approximation predicts the winning token for a given perturbation. We count how often each token wins across perturbed models, and compare the resulting distribution with the temperature-scaled token distribution. Our noise also reaches the logits through the weights, so it is correlated across tokens and depends on the prompt, which helps explain why the best-matching temperature varies from prompt to prompt. Finally, these works study perturbations for selection and voting, whereas we study the distribution of predictions before any selection, and show that the correspondence carries over to full generations in accuracy, problem coverage, and the structure of the solutions.

%They also relate weight perturbations to logit perturbations through a first-order approximation, test whether it predicts the greedy token of individual perturbed models, and discuss how logit noise relates to temperature. Our first-order explanation (Section~\ref{sec:mechanism}) takes the same view.

%\textbf{Parameter-efficient perturbations.} Normalization layers are known to be an efficient handle on a language model: tuning them alone adapts the model well \citep{qi2022parameter}. Gradient-free adaptation through weight perturbations also need not cover the whole parameter space \citep{kim2026not,dufour2026rethinking}. B-Trans \citep{yang2025many} places its noise at the normalization layers as an added offset. We instead perturb the existing normalization parameters. After adjusting the noise scale, these perturbations closely track full-weight perturbations in next-token distributions and in downstream pass@$k$.

\section{Conclusion}\label{sec:conclusion}
Much of the variation obtained by sampling a language model one token at a time can also be obtained by sampling a nearby model once and decoding greedily. We find that the frequency with which a token is preferred by nearby models closely resembles the probability assigned to it by the original model at an appropriate temperature. While this correspondence weakens as perturbations grow larger, we find it particularly surprising how much the two sampling procedures agree over entire generations, reaching similar accuracy and largely solving the same problems on code and math benchmarks. Much of this variation can be recovered by perturbing less than 0.01\% of the model's parameters in its normalization layers. Together, these findings suggest that the diversity of responses accessible through the output distribution of a language model is also reflected in its local weight-space neighborhood. This connection may help explain how Evolution Strategies explore effectively with greedy decoding and opens up the possibility of using the randomness already present in language model inference for continual learning.
%We studied what happens when a language model is sampled by perturbing its weights instead of sampling its tokens. Four findings stand out. First, at moderate perturbation strengths, the top-1 distribution of nearby models closely matches the token distribution of the original model at some temperature. Second, this temperature rises with the perturbation strength, making perturbation strength a knob for stochastic variation. Third, the correspondence carries over to full generations: on code and math benchmarks, weight-space sampling reaches similar accuracy to token-space sampling and solves largely the same problems. Fourth, perturbing only the normalization layers, less than 0.01\% of the parameters, recovers most of this variation.

%Our study has limits. We tested models of up to 8 billion parameters on factual-recall, code, and math tasks, and studied the correspondence at fixed model checkpoints. Testing it during fine-tuning, on larger models, and across many requests served by the same perturbed model are natural next steps. Taken together, our results recast language model sampling from being a choice among tokens to a choice among nearby models.

\section*{Acknowledgments}
This research was supported in part by JPMorgan AI Faculty Research Award.

\bibliographystyle{iclr2027_conference}
\bibliography{iclr2027_conference}

\clearpage
\appendix
\section{Behavioral overlap between weight and token sampling}
\label{app:behavior_overlap}

\subsection{Problem-coverage sampling and reference adjustment}
\label{app:behavior_coverage_protocol}

Let $\mathcal{P}$ denote the set of benchmark problems, and let $A$ and $B$ denote two matched batches. Define $S_A^{(k)}\subseteq\mathcal{P}$ as the problems solved at least $k$ times in batch $A$, and define $S_B^{(k)}$ analogously. For the source-specific reference, let $A_1$ and $A_2$ be two disjoint, equally sized batches drawn from the same procedure as $A$. The directional exclusive problem coverage $E_{A\rightarrow B}^{(k)}$ and its reference-adjusted value $\Delta_{A\rightarrow B}^{(k)}$ are then
\begin{equation}
\begin{aligned}
E_{A\rightarrow B}^{(k)}
&=
\frac{\left|S_A^{(k)}\setminus S_B^{(k)}\right|}{|\mathcal{P}|},
&
\Delta_{A\rightarrow B}^{(k)}
&=
E_{A\rightarrow B}^{(k)}-E_{A_1\rightarrow A_2}^{(k)}.
\end{aligned}
\label{eq:coverage_reference_adjustment}
\end{equation}

Setting $(A,B)=(W,T)$ gives $\Delta_{W\rightarrow T}^{(k)}$, the exclusive coverage of weight-space sampling over token-space sampling beyond that expected from ordinary variation between two weight-space sampling batches. Setting $(A,B)=(T,W)$ gives the reverse direction, adjusted using two disjoint token-space sampling batches.

We exclude the shared greedy generation, because including an identical sample in both sets would artificially increase their apparent agreement. We also exclude configurations in which more than $20\%$ of generations are truncated, since their coverage is not reliably comparable.

For each model--benchmark pair, we pool generations across the retained pure-arm settings: $s=0,T>0$ for token-space sampling and $T=0,s>0$ for weight-space sampling. The two pools can contain different numbers of generations because the sweep includes different numbers of temperature-only and weight-only settings, and the exclusion criteria can remove settings from the two arms asymmetrically. Comparing the complete pools would favor the procedure with more generations: additional attempts mechanically increase the probability of solving a problem at least $k$ times, even if the two procedures have identical per-generation behavior.

We therefore subsample both pools without replacement to a common budget of $n$ generations per problem. We limit $n$ to at most half the size of the smaller pool, allowing us to construct two disjoint batches of size $n$ from each procedure. The first batch from each procedure is used for the cross-procedure comparison, while the two batches from a given procedure provide its within-procedure reference. Thus, every set entering either comparison is constructed from the same number of generation attempts.

We repeat the matched-budget subsampling $200$ times and report the mean reference-adjusted exclusive coverage in Table~\ref{tab:coverage_overlap}, using the metric defined in~\eqref{eq:coverage_reference_adjustment}.

This adjustment is necessary because cross-method exclusive coverage contains two sources of disagreement: actual differences between the procedures and chance differences between finite samples. The within-procedure split estimates the second component while holding the generation budget and problem set fixed. Subtracting this reference therefore asks whether replacing a batch from the same procedure with a batch from the other procedure creates more exclusive coverage than finite sampling alone would produce. We construct the reference separately in each direction because weight-space sampling and token-space sampling may have different levels of within-procedure variability. A value near zero indicates no additional cross-method disagreement, a positive value indicates procedure-specific coverage beyond the reference, and a negative value indicates less exclusive coverage than expected from the within-procedure split.

\begin{center}
\small
\begin{tabular}{llrrr rrr}
\toprule
&&\multicolumn{3}{c}{$k=1$}&\multicolumn{3}{c}{$k=5$}\\
\cmidrule(lr){3-5}\cmidrule(lr){6-8}
Model & Benchmark & $T\to W$ & $W\to T$ & Diff. & $T\to W$ & $W\to T$ & Diff.\\
\midrule
OLMo & MBPP+ & $+0.1$ & $-0.1$ & $-0.2$ & $+0.3$ & $+0.9$ & $+0.6$\\
& LiveCodeBench & $+2.1$ & $-0.2$ & $-2.3$ & $-0.7$ & $+0.3$ & $+1.0$\\
& MathArena & $+1.4$ & $-0.6$ & $-2.0$ & $+2.4$ & $-1.2$ & $-3.6$\\
Qwen & MBPP+ & $-1.0$ & $+2.1$ & $+3.1$ & $-0.2$ & $+3.5$ & $+3.7$\\
& LiveCodeBench & $-0.5$ & $+1.5$ & $+2.0$ & $+0.4$ & $+0.7$ & $+0.3$\\
\bottomrule
\end{tabular}
\captionof{table}{Reference-adjusted exclusive coverage in percentage points. Diff. subtracts the $T\to W$ value from the $W\to T$ value. We omit Qwen/MathArena because of frequent truncation under weight sampling.}\label{tab:coverage_overlap}
\end{center}

Qwen/MBPP+ favors weight sampling whether we require one success or five (Table~\ref{tab:coverage_overlap}). OLMo/MathArena favors temperature at both thresholds. On OLMo/LiveCodeBench the direction changes: temperature more often finds at least one solution, but its advantage disappears when we require five. Which method looks better thus depends on both the problem set and what counts as solving a problem reliably.

\subsection{Structural-overlap sampling and metric}
\label{app:behavior_structure_protocol}\label{sec:behavior}

We characterize correct programs by normalized AST shape with identifiers, literals, and docstrings removed, control-flow constructs, and imported libraries.

For each descriptor $f\in\{\text{AST},\text{flow},\text{libraries}\}$, problem $p$, and matched batch $A$, let $F^{(f)}_{A,p}$ denote the distinct descriptor values among eight correct solutions sampled without replacement from that batch. We include only problems with enough correct solutions to construct these matched samples. Let $\mathcal{P}$ here denote the eligible problems. Using the generic batches $A$, $B$, $A_1$, and $A_2$ defined in Appendix~\ref{app:behavior_coverage_protocol}, directional structural overlap and its reference-adjusted value are
\begin{equation}
\begin{aligned}
O^{(f)}_{A\rightarrow B}
&=
\frac{1}{|\mathcal{P}|}
\sum_{p\in\mathcal{P}}
\frac{|F^{(f)}_{A,p}\cap F^{(f)}_{B,p}|}{|F^{(f)}_{A,p}|},
&
\Delta^{(f)}_{A\rightarrow B}
&=
O^{(f)}_{A\rightarrow B}-O^{(f)}_{A_1\rightarrow A_2}.
\end{aligned}
\label{eq:structure_reference_adjustment}
\end{equation}
This is exactly parallel to the coverage adjustment in~\eqref{eq:coverage_reference_adjustment}.

The denominator of $O^{(f)}_{A\rightarrow B}$ contains only the source descriptor set $F^{(f)}_{A,p}$, so reversing the direction changes the denominator and can reveal containment. For example, high overlap from weight-space sampling to token-space sampling but lower overlap in the reverse direction indicates that weight-space sampling produces a narrower repertoire largely contained within that of token-space sampling. Separate directional references remain necessary because the procedures can have different intrinsic structural diversity; comparing both directions against a single reference could mistake a difference in within-method diversity for a cross-method effect.

We repeat the matched-size sampling $1{,}000$ times and average the resulting values. A value near zero means that programs generated across the two procedures are as structurally similar as two samples from the same procedure. A negative value means that cross-method overlap is lower than within-method overlap and therefore provides evidence of a structural difference; a positive value means that cross-method overlap is greater than the within-method reference.

\begin{center}
\begin{minipage}{.85\linewidth}\centering
\includegraphics[width=.92\linewidth]{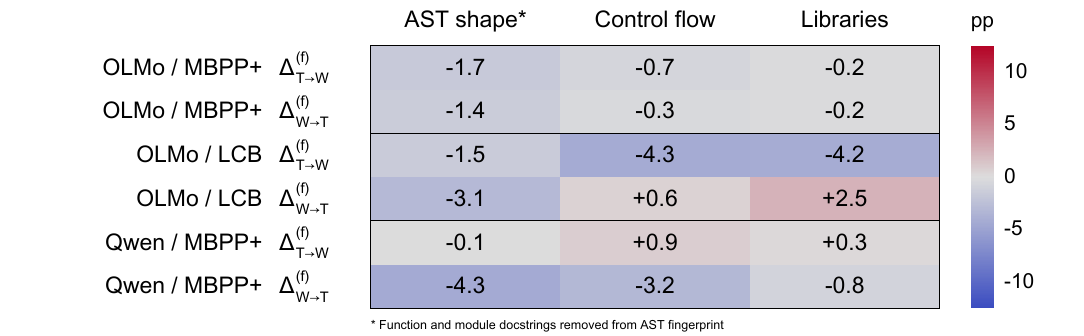}
\captionof{figure}{Reference-adjusted overlap in correct-program descriptors, in percentage points. Each direction uses its own within-method reference.}\label{fig:program_structure_overlap}
\end{minipage}
\end{center}

On OLMo/MBPP+, all three descriptors fall within 1.7 points of their references (Figure~\ref{fig:program_structure_overlap}). On OLMo/LiveCodeBench, control-flow and library overlap fall 4.3 and 4.2 points below the temperature-sampling reference, respectively. In the reverse direction both exceed the weight-sampling reference. On Qwen/MBPP+, the largest gap runs the other way: AST overlap is 4.3 points lower when comparing weight samples with temperature samples than when comparing two batches of weight samples.

For example, one MBPP+ problem asks whether the product of a list of integers is even. Temperature samples usually check whether any element is even; weight samples more often multiply the elements explicitly. Both implementations pass the tests. Other differences reflect how code is organized, such as wrapping a counting loop in a function. These descriptors capture both kinds of variation, so a difference in AST shape alone cannot identify a different algorithm.

\section{Joint sampling results on the common grid}\label{app:joint_grid}
\begin{center}
\begin{minipage}{.91\linewidth}
\centering\small
\begin{tabular}{llrrrr}
\toprule
Model & Benchmark & $T$ only & $s$ only & Joint & Joint gain \\
\midrule
OLMo & MBPP+ & 80.37 & 80.13 & 81.89 & $+1.52$ \\
 & LiveCodeBench & 39.77 & 39.18 & 41.52 & $+1.75$ \\
 & MathArena & 62.50 & 58.33 & 61.11 & $-1.39$ \\
\addlinespace
Qwen & MBPP+ & 78.40 & 83.26 & 84.49 & $+1.23$ \\
 & LiveCodeBench & 41.23 & 41.52 & 43.86 & $+2.34$ \\
 & MathArena & 43.06 & 36.11 & 40.97 & $-2.09$ \\
\bottomrule
\end{tabular}
\captionof{table}{Best pass@16 (\%) within the common grid. Joint gain is the best joint score minus the better single-method score, in percentage points.}\label{tab:joint_grid_summary}
\end{minipage}
\end{center}
\begin{figure}[htbp]
\centering
\includegraphics[width=.48\linewidth]{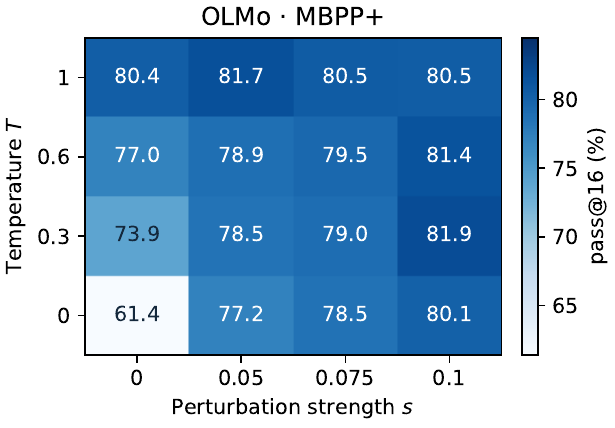}\hfill\includegraphics[width=.48\linewidth]{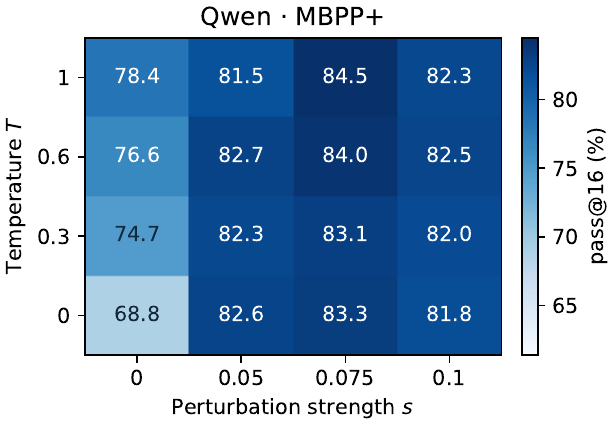}
\par
\includegraphics[width=.48\linewidth]{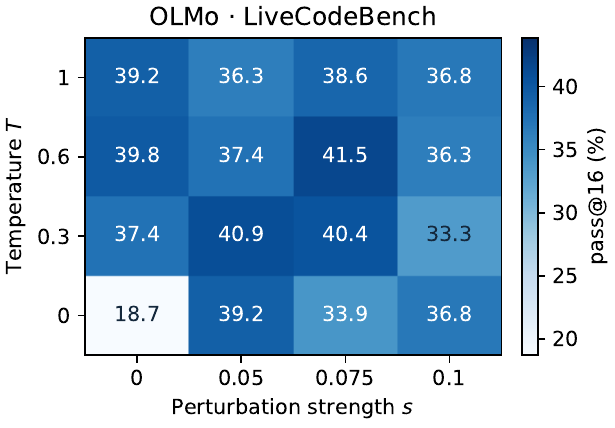}\hfill\includegraphics[width=.48\linewidth]{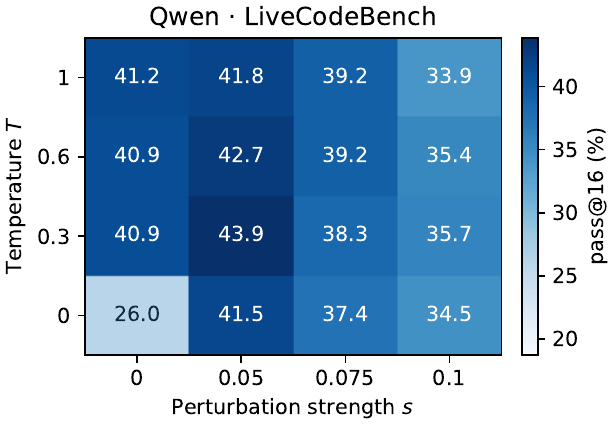}
\par
\includegraphics[width=.48\linewidth]{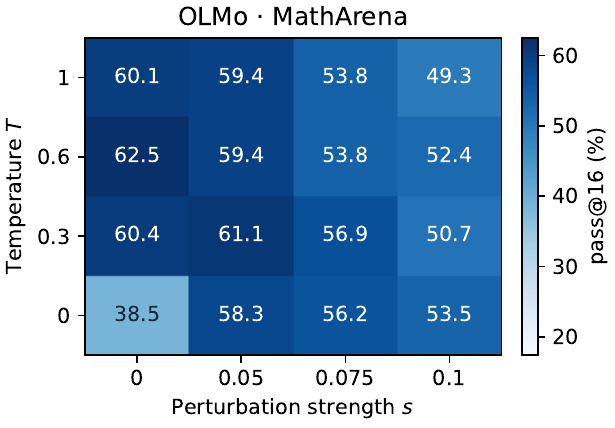}\hfill\includegraphics[width=.48\linewidth]{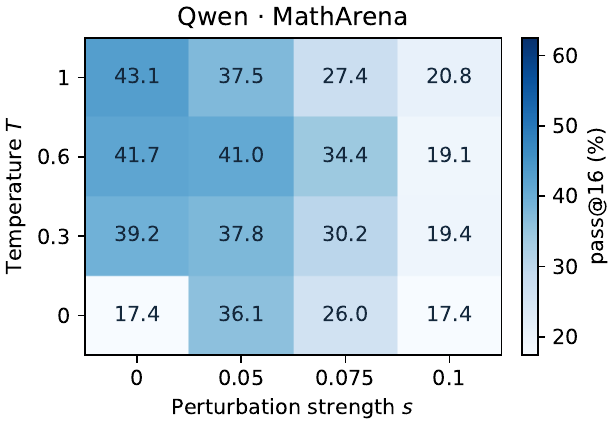}
\caption{Pass@16 across perturbation strengths and temperatures. Each cell gives the percentage of problems solved within 16 attempts. The two models share a color scale within each benchmark.}
\end{figure}
\clearpage
\section{Best-fitting temperatures across prompts}\label{app:temp-fits}
\begin{table}[ht]\centering\small
\caption{Exact percentages underlying Figure~\ref{fig:aggregate-analysisa}. Each column sums to 100\% within each model. Each 0.1 percentage point corresponds to one of the 1,000 prompts.}
\setlength{\tabcolsep}{3pt}\begin{tabular}{lrrrrrrrrrr}\toprule
\multicolumn{11}{c}{Qwen3-8B-Base}\\
$T^* \backslash s$ & 0 & 0.005 & 0.01 & 0.0125 & 0.025 & 0.05 & 0.075 & 0.1 & 0.125 & 0.15\\\midrule
0 & 95.3 & 87.9 & 74.8 & 65.5 & 23.6 & 0.2 & 0.0 & 0.0 & 0.0 & 0.0\\
0.3 & 4.3 & 12.0 & 25.1 & 34.5 & 75.8 & 73.0 & 10.6 & 0.8 & 0.2 & 0.2\\
0.6 & 0.4 & 0.1 & 0.1 & 0.0 & 0.6 & 26.3 & 81.9 & 68.6 & 31.8 & 11.8\\
0.8 & 0.0 & 0.0 & 0.0 & 0.0 & 0.0 & 0.5 & 7.1 & 27.9 & 55.9 & 56.1\\
1 & 0.0 & 0.0 & 0.0 & 0.0 & 0.0 & 0.0 & 0.4 & 2.5 & 10.8 & 27.3\\
1.2 & 0.0 & 0.0 & 0.0 & 0.0 & 0.0 & 0.0 & 0.0 & 0.2 & 1.3 & 4.5\\
1.5 & 0.0 & 0.0 & 0.0 & 0.0 & 0.0 & 0.0 & 0.0 & 0.0 & 0.0 & 0.1\\
\midrule
\multicolumn{11}{c}{OLMo-3-7B-Instruct}\\
$T^* \backslash s$ & 0 & 0.005 & 0.01 & 0.0125 & 0.025 & 0.05 & 0.075 & 0.1 & 0.125 & 0.15\\\midrule
0 & 96.2 & 92.3 & 84.1 & 78.2 & 51.3 & 14.6 & 2.0 & 0.4 & 0.3 & 0.5\\
0.3 & 3.8 & 7.6 & 15.8 & 21.7 & 46.8 & 70.9 & 54.4 & 28.7 & 12.6 & 7.1\\
0.6 & 0.0 & 0.1 & 0.1 & 0.0 & 1.8 & 13.1 & 37.0 & 54.5 & 52.7 & 35.5\\
0.8 & 0.0 & 0.0 & 0.0 & 0.1 & 0.1 & 1.3 & 5.7 & 13.8 & 27.7 & 41.9\\
1 & 0.0 & 0.0 & 0.0 & 0.0 & 0.0 & 0.1 & 0.9 & 2.6 & 6.2 & 13.6\\
1.2 & 0.0 & 0.0 & 0.0 & 0.0 & 0.0 & 0.0 & 0.0 & 0.0 & 0.5 & 1.4\\
1.5 & 0.0 & 0.0 & 0.0 & 0.0 & 0.0 & 0.0 & 0.0 & 0.0 & 0.0 & 0.0\\
\bottomrule
\end{tabular}\end{table}
\end{document}